\documentclass{article} 
\usepackage{iclr2026_conference,times}

\usepackage{amsmath,amsfonts,bm}

\def\eqref#1{equation~\ref{#1}}
\def\Eqref#1{Equation~\ref{#1}}

\def\1{\bm{1}}

\DeclareMathAlphabet{\mathsfit}{\encodingdefault}{\sfdefault}{m}{sl}
\SetMathAlphabet{\mathsfit}{bold}{\encodingdefault}{\sfdefault}{bx}{n}

\DeclareMathOperator*{\argmax}{arg\,max}

\usepackage[utf8]{inputenc} 
\usepackage[T1]{fontenc}    
\usepackage{hyperref}       
\usepackage{url}            
\usepackage{booktabs}       
\usepackage{amsfonts}       
\usepackage{nicefrac}       
\usepackage{microtype}      
\usepackage{xcolor}         

\usepackage{graphicx}
\usepackage{subcaption}
\usepackage{algorithm}
\usepackage[noEnd,commentColor=black]{algpseudocodex}
\usepackage[most]{tcolorbox}
\usepackage{float}
\usepackage{wrapfig}
\usepackage{lipsum}
\usepackage{colortbl}
\usepackage{soul}
\usepackage{enumitem}
\usepackage{multirow}
\usepackage{makecell}
\usepackage{tablefootnote}
\usepackage[para,online,flushleft]{threeparttable}
\usepackage[nameinlink,noabbrev]{cleveref}
\usepackage{siunitx}
\usepackage{amsmath}
\usepackage{amsthm}
\usepackage{wrapfig} 

\definecolor{rustorange}{RGB}{204,120,47}  
\definecolor{persimmon}{RGB}{236,88,0}    
\definecolor{tomatoorange}{RGB}{224,73,42} \definecolor{myorange}{HTML}{E67E22}

\definecolor{myblue}{rgb}{1,0.5,0}
\definecolor{urlteal}{HTML}{0F766E}
\hypersetup{
    colorlinks = true,
    linkcolor = {myorange},
    citecolor = {myorange},
    urlcolor=myorange,
    anchorcolor = black,
}

\fancypagestyle{firstpage}{\renewcommand{\headrulewidth}{0pt}}

\title{\ours{}: Performant Expressive Policy RL That Works Out of the Box}

\author{
Perry Dong \quad Kevin On \quad Junik Bae \quad Dorsa Sadigh \quad Chelsea Finn \\[0.1em]
     \normalfont \ Stanford University \\
     \ {\tt\small perryd@stanford.edu}
}

\providecommand{\ours}{EXPO2}

\iclrfinalcopy 
\begin{document}

\maketitle
\thispagestyle{firstpage}

\begin{abstract}
For reinforcement learning (RL) with expressive policies, such as diffusion
and flow-matching policies, to be practical, it must be both performant,
reaching high success with few environment samples, and easy to use, working
out of the box without per-task tuning. EXPO made progress toward both by
training the expressive policy only with a stable supervised objective, while
a lightweight edit policy and $Q$-based selection improve on its samples. We
view EXPO as alternating between an improvement step, which searches for
better actions, and an amortization step, which distills them into the
expressive policy. Because amortization can only be as good as the actions
it imitates, performance is determined by the improvement step. That step,
however, relies on the critic’s value estimates, which are prone to errors such as overestimation bias, and a stronger improvement step is more likely to exploit
the errors in critic learning. We
propose \ours{}, which trains several edit policies, each with its own critic
ensemble. Each set nominates its best action, and the nominees are scored by
the critics of all sets. Because each executed action must also be valued highly by critics that did not propose it, selection is less able to exploit any single critic's errors, enabling a stronger
improvement step. Across 10 challenging sparse-reward tasks, \ours{} is 1.9$\times$ more sample
efficient than EXPO and 2.9$\times$ more sample efficient than the next
strongest prior method.
\end{abstract}

\section{Introduction} \label{sec:introduction}

Expressive generative policies, such as diffusion and flow-matching policies,
have become the dominant choice for learning robot behaviors from
demonstrations~\citep{intelligence2025pi05,geminiroboticsteam2025geminirobotics}. Reinforcement learning (RL) offers a natural way
to improve these policies beyond the quality of their data, and designing
such algorithms has become a central goal of recent RL research~\citep{dong2026expoftsampleefficientreinforcementlearning,xu2026rltokenbootstrappingonline}.
For RL to be practical in settings such as post-training robotics foundation
models, particularly in the real world, it must be both \emph{performant},
reaching high success with as few environment samples as possible, and
\emph{stable and easy to tune}, working out of the box on new tasks and settings without
extensive hyperparameter search. The central obstacle to improving these expressive policies online is that value maximization is unstable because value gradients must be
propagated through a long denoising chain. One approach that addresses this is EXPO~\citep{dong2026expo},
which uses a lightweight edit policy to maximize value instead of the expressive policy itself, and a $Q$-based selection step that improves on the base policy's samples, while the base policy is trained only
with a stable imitation objective on the replay buffer. This design substantially improves sample
efficiency and stability in online fine-tuning. In this paper, we take a
closer look at this recipe, with the goal of designing an
algorithm that is more performant
and works out of the box across tasks.

To understand how to improve this recipe, we view EXPO as alternating between an \emph{improvement} step,
which searches for a better action than the base policy proposes, and an
\emph{amortization} step, which absorbs the improvements back into the base
policy. Amortization is supervised and provides the stability essential for effective fine-tuning, but it can only be
as good as the actions from the improvement step. This means the performance is ultimately determined
by the improvement step. The improvement step, however, relies on the critic's
value estimates, which are prone to errors such as
overestimation bias, a problem extensively studied in the RL literature~\citep{Thrun-1993-15908,
hasselt2010double, fujimoto18addressing}. A stronger improvement step is more likely to exploit the errors in critic learning, and this creates a fundamental tension. Better performance requires a stronger
improvement step, yet a stronger improvement step increasingly exploits the
critic's errors.

Strengthening the improvement step therefore requires reducing the effect of
critic errors on the selected actions. A natural idea to address this is to use standard remedies, such as taking
the minimum over two critics or over a random subset of an ensemble, which are techniques already used in EXPO. However, because a single edit policy is
trained against every critic in the ensemble, the critics' errors are
correlated, and the edit policy can exploit them all at once. As shown in~\Cref{fig:critics}, simply increasing the number of critics in the ensemble does not improve performance. We hypothesize that error exploitation during policy improvement is a coupled process between a critic and the policy trained against it. The critics
exhibit estimation errors, the edit policy learns to exploit
these errors, and the critics then bootstrap from the exploited actions,
forming a feedback loop. Because this loop is specific to each set of edit policy and critics, we expect errors amplified within one set to transfer less readily to another.
Building on these insights, we propose \ours{}, a method that strengthens the
improvement step by training several edit policies, each jointly with its own
critic ensemble and independently of the others, and judging every proposal by
all of the critics. Action selection then proceeds in two stages. First, each set of edit policy and critics nominates its best
action according to its own critic. Second, the nominees are scored by the critics of all
sets, and the highest-scoring action is executed and amortized into the base policy. A candidate therefore cannot win merely by exploiting the errors of its own
critic, since it must also be valued highly by critics trained against
different edit policies, resulting in stronger improvement.

The main contribution of this paper is \ours{}, a method for RL fine-tuning of
expressive policies that builds on EXPO. \ours{} retains everything that makes
EXPO stable and effective, as the base policy is still trained only with a
supervised objective and value maximization is still performed by
edit policies. On top of this, \ours{} addresses the tension between
strengthening the improvement step and exploiting critic errors, which yields
higher performance and better sample efficiency. Empirically, \ours{} is also far less sensitive to key hyperparameters and works out of the box across all tasks. Across challenging simulated continuous-control
environments, \ours{} improves sample efficiency over EXPO by $1.9\times$ and over the next strongest prior method by 2.9$\times$.

\begin{figure}[t!]
    \centering
    \vspace{-0.6cm}
    \includegraphics[width=0.99\columnwidth]{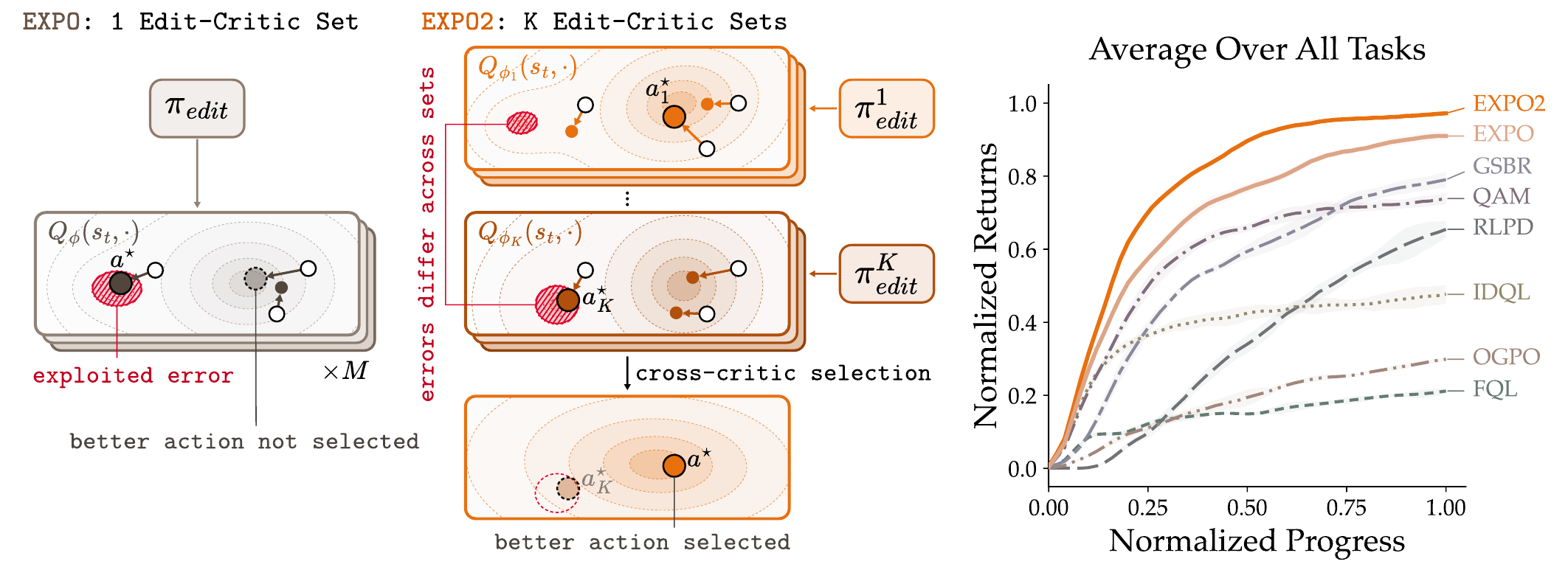}
    \caption{\textbf{\ours{} strengthens the improvement step without amplifying
critic exploitation.}
\emph{Left:} EXPO trains one edit policy against all critics, so it exploits
their shared errors. \ours{} trains each edit policy with its
own critic ensemble, and a nominee must also be valued highly by the other
sets' critics.
\emph{Right:} Normalized return averaged over 10 tasks.}
    \vspace{-0.3cm}
    \label{fig:main}
\end{figure}

\section{Related Work}

\paragraph{Reinforcement learning with expressive policies.}
Expressive policies, such as diffusion and flow-matching
policies~\citep{ black2026pi0visionlanguageactionflowmodel,Chi-RSS-23}, have become a dominant choice
for robot control because they can capture complex, multimodal action
distributions. Recent RL works have focused on training with expressive policies, for applications such as fine-tuning large
pretrained robot policies~\citep{dong2026expoftsampleefficientreinforcementlearning,dong2026reinforcement,xu2026rltokenbootstrappingonline,pmlr-v305-wagenmaker25a}. The central difficulty in optimizing these policies with RL is
how to maximize value through their iterative sampling process. Prior methods take several approaches. Some backpropagate the critic through
the denoising chain or guide sampling with action
gradients~\citep{fang2025diffusion,pmlr-v235-psenka24a,wang2023diffusion, 
yang2023policyrepresentationdiffusionprobability}. Others make the policy
easier to differentiate, either by replacing the diffusion policy with a
few-step consistency policy~\citep{ding2024consistency} or by distilling a
flow policy into a one-step policy~\citep{pmlr-v267-park25f}.
A third group
uses only critic values, through methods such as weighted regression or policy
gradients~\citep{mcallister2026flow, ren2025diffusion, pmlr-v202-lu23d,
NEURIPS2024_6111371a}, and others construct step-wise
objectives that avoid backpropagation through time~\citep{li2026qlearning}. Others
leave the pretrained policy's weights untouched and instead run RL over its
input noise, steering the policy through its latent
space~\citep{pmlr-v305-wagenmaker25a}, or by training a separate actor
that is regularized to stay near the support of the pretrained policy's
samples~\citep{xu2026gsbrgeometricsupportbehavior}. A separate line trains the generative policy
only with a supervised objective and improves on its samples instead, either
by selecting among them with a critic~\citep{
chen2023offline, hansenestruch2023idqlimplicitqlearningactorcritic,pmlr-v139-ghasemipour21a} or by refining them with a residual or
gradient step~\citep{yuan2025policy}.
EXPO~\citep{dong2026expo} combines the stability of training
the generative model with supervised learning
and value maximization with a separate edit policy and $Q$-based selection. This combination yields
stable value maximization and substantial gains in sample efficiency. In this work, we build on EXPO to strengthen its improvement step for even more effective and sample efficient learning.

\paragraph{Critic estimation errors.}
Learning accurate value functions in deep RL is notoriously difficult because
of estimation and approximation errors. One prominent example is overestimation bias.
Maximizing over noisy value estimates yields a positively biased
target~\citep{Thrun-1993-15908}. Double Q-learning~\citep{vanhasselt2015deepreinforcementlearningdouble,hasselt2010double} reduces this bias by selecting
an action with one estimator and evaluating it with another, and clipped double
Q-learning~\citep{fujimoto18addressing} takes the minimum over two critics, an
idea since extended to larger ensembles, random subsets
(REDQ), and truncated quantiles~\citep{an2021uncertaintybasedofflinereinforcementlearning,chen2021randomized,Lan2020Maxmin, 
pmlr-v119-kuznetsov20a}. EXPO already uses these remedies, but they do not address the coupling between the
critics and the edit policy trained against them, which correlates the
critics' errors and lets the edit policy exploit all of them at once.
Unlike prior uses of multiple critics or actors to reduce estimation
bias~\citep{NEURIPS2022_7423902b, lyu2021efficientcontinuouscontroldouble},
\ours{} focuses on better action
selection and, in turn, a stronger improvement step. Our approach is
complementary to existing error-reduction techniques such as REDQ, which can still be used to train each set of critic ensemble.

\paragraph{Reinforcement learning that works out of the box.}
For RL to be practical in the real world, for example to fine-tune large
pretrained robot policies, it must work without extensive per-task tuning. A
large body of work aims to make off-policy RL more reliable, through
normalization, dropout, and resets that permit high update-to-data
ratios~\citep{bhatt2024crossq, doro2023sampleefficient,pmlr-v162-nikishin22a,hiraoka2022dropout}, and through regularized architectures whose single
configuration transfers across benchmarks~\citep{
lee2025simba, fujimoto2025towards, NEURIPS2024_cd3b5d2e,hansen2024tdmpc}. Other work studies which
design choices matter when fine-tuning large pretrained policies with RL~\citep{dong2026really,jia2026reinforcementlearningvlasrequires,wagenmaker2025posteriorbehavioral}. Nearly all of these results, however, use Gaussian or deterministic actors or
concern components other than the RL algorithm itself. Expressive-policy methods typically introduce quantities~\citep{xu2026gsbrgeometricsupportbehavior,li2026qlearning,pmlr-v267-park25f,ding2024consistency,NEURIPS2024_6111371a} such as a behavior-regularization weight, a
guidance temperature, or the number of sampled actions, and their performance
can vary widely with these choices. EXPO is a step toward expressive-policy RL
that works out of the box, performing well across environments with little
tuning beyond its edit scale, which is tuned per task. \ours{} reduces even this remaining dependence. Empirically, EXPO2 is also far less sensitive to key hyperparameters, specifically the edit scale and the number of sampled actions
(Section~\ref{sec:vs-expo}), and works out of the box across
all tasks.

\section{Background} \label{sec:background}

We consider a Markov decision process $(\mathcal{S}, \mathcal{A}, P, r,
\gamma, \rho_0)$ with continuous actions $\mathcal{A} \subseteq \mathbb{R}^d$,
transition dynamics $P(s' \mid s, a)$, reward function $r(s, a)$, discount
factor $\gamma \in [0, 1)$, and initial state distribution $\rho_0$. At each
timestep $t$, the agent observes $s_t$, takes an action $a_t \sim \pi(\cdot
\mid s_t)$, and receives reward $r_t = r(s_t, a_t)$; transitions are stored
in a replay buffer $\mathcal{D}$. The goal is to maximize the expected
discounted return $J(\pi) = \mathbb{E}_{\pi}\big[\sum_{t=0}^{\infty} \gamma^t
r_t\big]$. We assume access to a prior, such as an offline dataset $\mathcal{D}_0$ that can be used to load the replay buffer or fine-tune the policy with supervised learning, or a pretrained policy $\pi_{\text{base}}$, to start online training.

\paragraph{EXPO~\citep{dong2026expo}.}
EXPO maintains two policies: an expressive base policy
$\pi_{\text{base}}(a \mid s)$, trained only with a supervised objective on the replay buffer, and a
lightweight Gaussian edit policy $\pi_{\text{edit}}(\hat a \mid s, a)$, whose
output $\hat a \in [-\beta, \beta]$ is added to a base action $a$. $\beta$ is a hyperparameter that controls how far the edits can deviate from the base policy. The edit
policy is trained to maximize the critic, for example using a standard SAC~\citep{haarnoja2018softactorcritic} objective,
\begin{equation}
    \mathcal{L}(\pi_{\text{edit}}) = -\mathbb{E}_{(s,a) \sim \mathcal{D},\,
    \hat a \sim \pi_{\text{edit}}(\cdot \mid s, a)}
    \big[Q_\phi(s, a + \hat a) - \alpha \log \pi_{\text{edit}}(\hat a \mid s,
    a)\big].
    \label{eq:edit-expo}
\end{equation}
Because the edit is added to the base action, value maximization never
requires backpropagating through $\pi_{\text{base}}$, and the bound $\beta$
keeps the edited actions close to those the base policy proposes. For both
acting and TD backups, EXPO uses an \emph{on-the-fly} (OTF) policy, which
draws $N$ base actions $a_i \sim \pi_{\text{base}}(\cdot \mid s)$, edits each
into $\tilde a_i = a_i + \hat a_i$, and selects the candidate with the highest
estimated value,
\begin{equation}
    a^\star(s) = \operatorname*{arg\,max}_{a \in \bigcup_{i=1}^{N}\{a_i, \tilde a_i\}} Q_\phi(s, a).
    \label{eq:otf-bg}
\end{equation}
The critic is trained with temporal difference (TD) learning, using the OTF action at the next
state and a target network $Q_{\phi'}$,
\begin{equation}
    \mathcal{L}(\phi) = \mathbb{E}_{(s_t, a_t, r_t, s_{t+1}) \sim
    \mathcal{D}}\Big[\big(r_t + \gamma\, Q_{\phi'}(s_{t+1}, a^\star(s_{t+1}))
    - Q_\phi(s_t, a_t)\big)^2\Big].
    \label{eq:td-expo}
\end{equation}

\newcommand{\pibase}{\pi_{\text{base}}}
\newcommand{\piedit}[1]{\pi^{#1}_{\text{edit}}}
\newcommand{\Qbar}{\bar{Q}}
\newcommand{\piotf}{\pi_{\text{OTF}}}
\ifdefined\argmax\else\newcommand{\argmax}{\operatorname*{arg\,max}}\fi

\section{\ours{}: Performant Expressive Policy RL That Works Out of the Box}
\label{sec:method}
 
Our goal is to design an algorithm that builds on the efficiency and stability of EXPO while
achieving higher performance and working out of the box. We begin by viewing
EXPO as an \emph{improvement} step followed by an \emph{amortization} step
(Section~\ref{sec:method-view}). This view motivates algorithmic changes that
strengthen the improvement step by training independent edit--critic sets and selecting actions under all critics
(Section~\ref{sec:method-pairs}). Finally, we describe
implementation details (Section~\ref{sec:method-practical}).

\begin{figure}[t!]
    \centering
    \vspace{-0.6cm}
    \includegraphics[width=0.99\columnwidth]{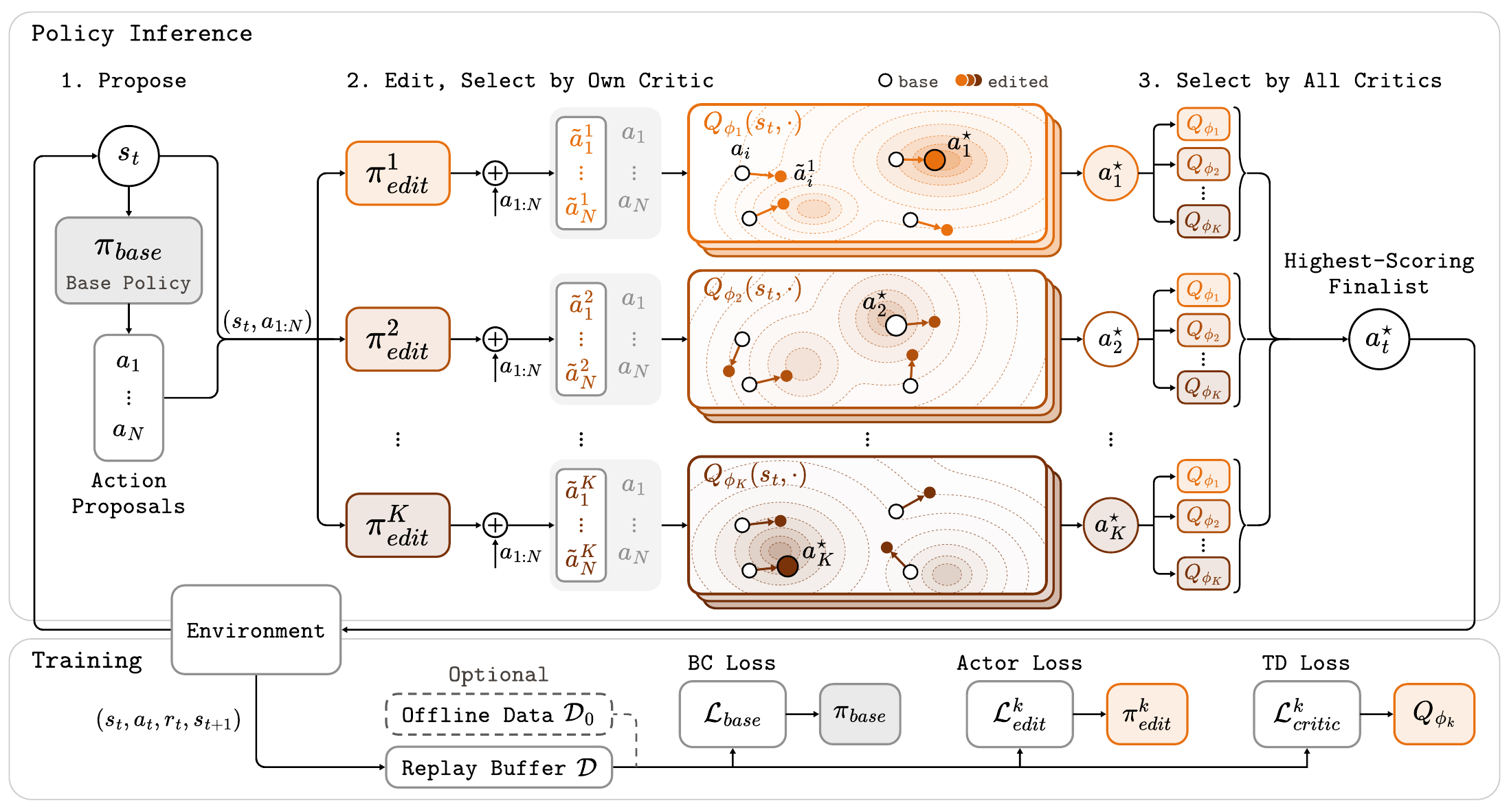}
    \caption{\textbf{Overview of \ours{}.}
\emph{Top:} The base policy proposes $N$ actions, each edit--critic set
nominates its best candidate $a^\star_k$ under its own critics, and the
nominee scored highest by all critics is executed.
\emph{Bottom:} The base policy is trained with a supervised loss, and each edit
policy and its critic ensemble are trained only against each other.}
    \vspace{-0.3cm}
    \label{fig:main}
\end{figure}

\subsection{EXPO as Improvement and Amortization}
\label{sec:method-view}
 
EXPO enables effective fine-tuning by continually proposing edits to bring the base policy actions toward higher value distributions, while absorbing these better actions into the base policy. This can be viewed as two steps. In the \textbf{improvement} step, the OTF
policy draws $N$ base actions $a_i \sim \pibase(\cdot \mid s)$, edits each into
$\tilde a_i = a_i + \hat a_i$ with $\hat a_i \sim \piedit{}(\cdot \mid s, a_i)$, and executes the
highest-value candidate; the critic and edit policy are trained alongside with their own losses.
In the \textbf{amortization} step, the base policy imitates the data in the replay buffer, whose
online entries are the executed actions:
\begin{align}
    \text{improvement:} \quad & a^\star(s) = \operatorname*{arg\,max}_{a \in \bigcup_{i=1}^{N}\{a_i, \tilde a_i\}} Q_\phi(s, a),
    \label{eq:otf}\\
    \text{amortization:} \quad & \min_{\psi}\; \mathbb{E}_{(s, a) \sim \mathcal{D}}
    \big[-\log \pibase^{\psi}(a \mid s)\big],
    \label{eq:amortize}
\end{align}
where, in practice, the
log-likelihood is replaced by the flow-matching or diffusion loss of the base policy. The same
selection rule is used both for interaction and for the TD backup, where the target takes the
highest-value candidate at the next state.
 
\paragraph{Performance is set by the improvement step.} \Eqref{eq:amortize} trains the base policy with a supervised objective,
which keeps training stable and lets the base policy generate actions selected by the improvement step for better future action generation. It, however, does not improve on them, so the base policy can become only as
good as the actions the improvement step selects. Since the base policy can only be as good as the
actions the improvement step selects, better performance requires a stronger improvement step.
EXPO's
improvement step can be strengthened by drawing more samples $N$ or by
increasing the edit scale $\beta$, but both make the critic's errors easier to
exploit. Writing the learned critic as $Q_\phi = Q^\pi + \epsilon_\phi$, where
$\epsilon_\phi$ denotes its error, the improvement step selects
\begin{equation}
    a^\star \;=\; \operatorname*{arg\,max}_{a \in \bigcup_{i=1}^{N}\{a_i,\tilde a_i\}}
    \big[\, Q^\pi(s, a) + \epsilon_\phi(s, a) \,\big],
    \label{eq:select}
\end{equation}
a larger $N$ gives
the argmax more opportunities to select a candidate with a large positive
error, and a larger $\beta$ moves candidates away from the data, where
$\epsilon_\phi$ tends to be larger. In both cases, a stronger improvement step
makes it more likely that $a^\star$ is selected for its error rather than its
true value. This creates a fundamental tension, since better performance requires a
stronger improvement step, yet a stronger improvement step increasingly
exploits the critic's errors.

\paragraph{Why more critics do not help.}
A standard remedy for critic errors such as overestimation is to take the
minimum over two critics~\citep{fujimoto18addressing} or over a random subset
of an ensemble~\citep{chen2021randomized}, both of which EXPO already uses. Yet
enlarging the ensemble does not improve EXPO's performance
(Figure~\ref{fig:critics}). All ensemble members are regressed to targets computed from the same edit policy's candidates, and that edit policy is trained against all of them at once, so we hypothesize that their errors become correlated. We attribute this correlation to a feedback loop between the critics and the edit policy trained against them, 
\begin{equation}
    \max_{\theta}\; \mathbb{E}\big[\,Q^\pi(s, a + \hat a) + \epsilon_\phi(s, a + \hat a)\,\big],
    \qquad
    y = r + \gamma \max_{a' \in \bigcup_{i=1}^{N}\{a'_i, \tilde a'_i\}} Q_{\phi'}(s', a').
    \label{eq:loop}
\end{equation}
The edit policy (left) is rewarded for the critic's error, so it can move candidates toward actions the critic overestimates. The critic's target (right) maximizes over those same candidates, so these overestimates can be bootstrapped back into the critic.

\subsection{Independent Edit Policies and Critic Ensembles}
\label{sec:method-pairs}

Reducing the effect of critic errors on action selection therefore requires
critics whose errors are not amplified by the same loop. \ours{} achieves this
by running several such loops separately. We now describe this procedure. 

\paragraph{Learning Independent Edit Policies and Critics.}  \ours{} learns $K$ edit policies on top
of a single base policy $\pibase$, each paired with its own critic ensemble,
and each critic ensemble is updated using only its own edit policy. Formally,
\ours{} learns $K$ sets $\{(\piedit{k}, Q_{\phi_k})\}_{k=1}^{K}$, where
$\piedit{k}$ is an edit policy with edit scale $\beta_k$, and
$Q_{\phi_k} = \{Q_{\phi_k^j}\}_{j=1}^{M}$ is an independently initialized
ensemble of $M$ critics with target networks $Q_{\phi_k'}$. Given base actions $a_i \sim \pibase(\cdot \mid s)$ for
$i = 1, \dots, N$, which are shared across sets, edit policy $k$ produces the
edited actions $\tilde a_i^{k} = a_i + \hat a_i^{k}$ with
$\hat a_i^{k} \sim \piedit{k}(\cdot \mid s, a_i)$. Each critic ensemble and its
edit policy are trained only against each other,
\begin{align}
    \mathcal{L}(\phi_k) &= \mathbb{E}_{\mathcal{D}}\Big[\textstyle
    \big(y_k - Q_{\phi_k}(s,a)\big)^2\Big], \qquad
    \displaystyle y_k = r + \gamma \max_{a' \in \bigcup_{i=1}^{N}\{a'_i,\, \tilde a'^{k}_i\}} Q_{\phi_k^{\prime}}(s', a'),
    \label{eq:pair-target}\\
    \mathcal{L}(\theta_k) &= \mathbb{E}_{(s, a) \sim \mathcal{D},\,
    \hat a \sim \piedit{k}(\cdot \mid s, a)}
    \big[-Q_{\phi_k}(s, a + \hat a) + \Omega(\theta_k; s, a, \hat a)\big],
    \label{eq:edit-loss}
\end{align}
where $a'_i$ and $\tilde a'^{k}_i$ are the base and edited actions drawn at
$s'$, and $\Omega$ is a regularizer on the edit, for example a max entropy loss. Thus $Q_{\phi_k}$ never bootstraps through, and
is never maximized by, another set's edit policy.

\ours{} is agnostic to the form of the edit policy. Any edit policy that can be
trained to stably maximize its critics can be used to improve the base actions and therefore is an option for the edit policy. EXPO's Gaussian edit policy with an
entropy bonus is one such choice. One-step flow edit policies are also an option.

\paragraph{Cross-Critic Action Selection. }

To reduce the effect of errors on action selection, \ours{} selects actions in two stages. First, each set of edit policy and critic ensembles nominate an action
using its own critics. Following this, the critics of all sets then choose among the
nominees. The executed action is
\begin{equation}
    a_k^\star = \argmax_{a \in \bigcup_{i=1}^{N}\{a_i,\, \tilde a_i^{k}\}}
    Q_{\phi_k}(s, a), \qquad
    a^\star = a^\star_{k^\star}, \quad
    k^\star = \argmax_{k \in [K]} \; \min_{l \in [K]}
    Q_{\phi_l}(s, a_k^\star).
    \label{eq:selection}
\end{equation}
The first stage
applies EXPO's selection rule within each set, so the nominee $a_k^\star$ is
the action that the $k$'th edit policy and critic ensemble would execute on its own. The second stage scores each
nominee by its minimum value across all sets' critics and executes the
highest-scoring action. A nominee that wins within its own set by exploiting
$Q_{\phi_k}$ is therefore rejected unless critics trained against other edit
policies also value it highly. The executed action gets stored in the replay
buffer and amortized by $\pibase$ through \Eqref{eq:amortize}.

\subsection{Practical Implementation}
\label{sec:method-practical}
 
The primary base policy used in the experiments in this paper is a DDPM diffusion policy trained with a supervised loss on the replay buffer. We use $K = 3$ with edit
scales $(\beta_1, \beta_2, \beta_3) = (0.05, 0.05, 0.05)$. We also use one-step flow edit policies. Because the flow edit has no
easily optimizable density, we set $\Omega = 0$. In practice, we relax full independence for efficiency. The same replay buffer is used to perform updates. Each critic ensemble still
bootstraps through, and is maximized by, only its own edit policy, which keeps
the feedback loops of different sets separate.

\ours{} operates both with chunked and non-chunked policies. For a chunk size of $H$, the base policy samples a chunk
$a_{t:t+H} \in \mathbb{R}^{H \times d}$, each edit policy edits the full chunk
in one step, and each critic estimates the value of the whole chunk,
$Q_{\phi_k^j}(s_t, a_{t:t+H})$. The critics are trained with the $H$-step target
\begin{equation*}
    y_k = \textstyle\sum_{h=0}^{H-1} \gamma^{h} r_{t+h}
    + \gamma^{H} Q_{\phi_k'}(s_{t+H}, a'_k),
\end{equation*}
where $a'_k$ is selected at $s_{t+H}$ as in \Eqref{eq:pair-target}. Treating
the chunk as a single action leaves the rest of the method unchanged.
Detailed hyperparameters are listed in Appendix~\ref{app:hyperparameters}.
 
\begin{algorithm}[t]
\caption{\ours}
\label{alg:ours}
\begin{algorithmic}[1]
\Require Optional prior data $\mathcal{D}_0$; optional pre-trained $\pibase$; number of
sets $K$; edit scales $\{\beta_k\}_{k=1}^{K}$; number of samples $N$; UTD
ratio $G$; target rate $\tau$
\State $\mathcal{D} \gets \mathcal{D}_0$; independently initialize
$\piedit{k}$, $Q_{\phi_k}$, and $\phi_k' \gets \phi_k$ for $k \in [K]$
\While{training}
    \State Sample $a_{1:N} \sim \pibase(\cdot \mid s_t)$ and, for each $k$,
    edits $\hat a^{k}_i \sim \piedit{k}(\cdot \mid s_t, a_i)$ for $i \in [N]$
    \State Each set nominates $a_k^\star$ with its own critics; select the
    nominee $a^\star_t$ with the highest minimum over all sets' critics
    (\Eqref{eq:selection})
    \State Execute $a^\star_t$ and add $(s_t, a^\star_t, r_t, s_{t+1})$ to
    $\mathcal{D}$
    \For{$g = 1, \dots, G$}
        \State Sample a mini-batch from $\mathcal{D}$
        \State \textbf{for} $k \in [K]$ \textbf{in parallel:} update
        $Q_{\phi_k}$ with \Eqref{eq:pair-target};
        $\phi_k' \gets (1 - \tau)\, \phi_k' + \tau\, \phi_k$
    \EndFor
    \State \textbf{for} $k \in [K]$ \textbf{in parallel:} update
    $\piedit{k}$ with \Eqref{eq:edit-loss} on a mini-batch from $\mathcal{D}$
    \State Update $\pibase$ with supervised loss (\Eqref{eq:amortize}) on a
    mini-batch from $\mathcal{D}$ \Comment{amortization}
\EndWhile
\end{algorithmic}
\end{algorithm}
 
\section{Experiments} \label{sec:experiments}

Our experiments aim to answer the following key questions:
\begin{enumerate}[label=\textbf{(Q\arabic*)}, leftmargin=*]
    \item How does \ours{} compare to state-of-the-art methods in sample
    efficiency and final performance?
    \item Which components of \ours{} are most important for performance?
    \item What does \ours{} improve over EXPO?
\end{enumerate}

\subsection{Experimental Setup} \label{sec:setup}

\paragraph{Environments.}
We evaluate on 10 sparse-reward continuous-control tasks across two
domains. From OCBench~\citep{park2026behavioralcloningmystery}, we use
\texttt{switch-3x3}, \texttt{switch-4x4}, \texttt{hanoi-single},
\texttt{chamber-easy}, \texttt{block-single}, and \texttt{block-double},
which require long-horizon, multi-stage manipulation. From
Robomimic~\citep{pmlr-v164-mandlekar22a}, we use \texttt{Lift}, \texttt{Can},
\texttt{Square}, and \texttt{Tool Hang}, which require precise manipulation. For each task, the agent is given an offline
dataset of demonstrations; dataset details are in
Appendix~\ref{app:datasets}.

\paragraph{Settings.}
All experiments were performed online with offline data. All networks are initialized from
scratch, without offline pretraining. We sample half of each mini-batch from the offline dataset and half from the online replay buffer.
\ours{} uses the same hyperparameter configuration, including a single edit
scale, across all tasks within each domain; see Appendix~\ref{app:hyperparameters}.
All results are averaged over 3 seeds, with
shaded regions showing one standard deviation across seeds.

\paragraph{Baselines.}
We compare against strong state-of-the-art methods for RL with
expressive policies and with prior data.
\textbf{EXPO}~\citep{dong2026expo} is the algorithm we build on. EXPO features stable value maximization through maximizing the Q-function with an edit policy and updating the base policy with supervised learning.
\textbf{RLPD}~\citep{pmlr-v202-ball23a} is a sample-efficient algorithm that uses a Gaussian policy and leverages prior data in online training.
\textbf{IDQL}~\citep{hansenestruch2023idqlimplicitqlearningactorcritic} trains a diffusion policy with
imitation learning and selects among its samples with a critic trained using an expectile loss.
\textbf{FQL}~\citep{pmlr-v267-park25f} trains a one-step policy to maximize value
while distilling from a flow policy trained with imitation learning.
\textbf{QAM}~\citep{li2026qlearning} optimizes a flow policy with a step-wise
adjoint-matching objective that uses the critic's action gradient without
backpropagation through time.
\textbf{OGPO}~\citep{patil2026ogpo} trains a flow policy with
a PPO-style objective, using an off-policy critic to estimate advantages without additional environment interaction.
\textbf{GSBR}~\citep{xu2026gsbrgeometricsupportbehavior} regularizes online RL by the distance to the
support of the base policy rather than by its likelihood.

\subsection{How Does \ours{} Compare to Prior Methods? (Q1)} \label{sec:results}

\begin{figure}[t!]
    \centering
    \vspace{-0.6cm}
    \includegraphics[width=0.99\columnwidth]{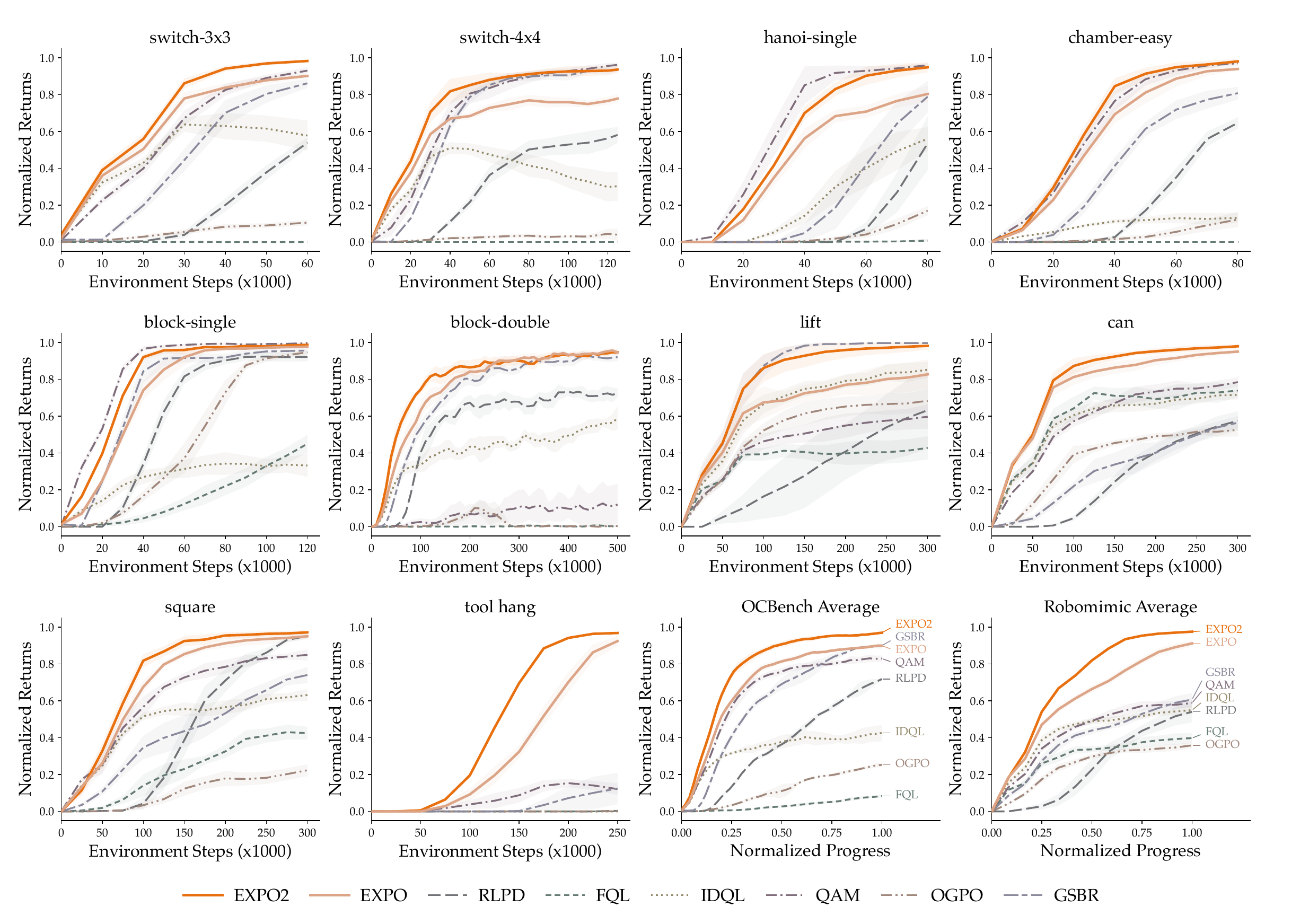}
    \vspace{-0.3cm}
    \caption{
        \footnotesize
        \textbf{Results on 10 challenging manipulation tasks.} \ours{}
        matches or exceeds the best baseline on every task and achieves the
        highest average performance on both domains. The benefit is largest
        on the long-horizon \texttt{switch} and \texttt{hanoi} tasks and on
        \texttt{Tool Hang}, the hardest Robomimic task, where most prior
        methods fail to make progress.
    }
    \vspace{-0.3cm}
    \label{fig:main}
\end{figure}

Figure~\ref{fig:main} shows the results. \ours{} matches or exceeds the best
baseline on all 10 tasks and consistently outperforms EXPO, the strongest prior method. \ours{} reaches EXPO's
final average performance in roughly half the environment steps on both domains.
\ours{} shows the largest gains on the harder tasks. On \texttt{hanoi-single} and \texttt{switch-4x4}, \ours{} reaches normalized returns of
0.97 and 0.94, compared with 0.83 and 0.79 for EXPO. On \texttt{Tool Hang},
\ours{} reaches near-perfect performance after roughly 175K steps, while EXPO
requires the full 250K steps to approach it and all other methods remain
below 0.2 in normalized returns. On the easier tasks, \texttt{block-single}, \texttt{block-double},
and \texttt{lift}, several methods saturate the performance, and \ours{} matches the best of
them.

Among the remaining baselines, GSBR is the most competitive on
OCBench, approaching the performance of EXPO.
QAM is also competitive on most OCBench tasks, but fails to make progress on \texttt{block-double}.
However, \ours{} performs better in overall performance and sample efficiency on both OCBench and Robomimic.
OGPO and FQL achieve much lower average performance in both domains and fail to make progress on the \texttt{switch} tasks and \texttt{block-double}.
IDQL makes progress on most tasks but achieves substantially lower final performance than \ours{}; its performance also degrades over training on
\texttt{switch-3x3} and \texttt{switch-4x4}. RLPD eventually learns several tasks but is far less sample efficient, likely because its Gaussian
policy does not capture the complex action representation.

\subsection{Which Components Matter? (Q2)} \label{sec:ablations}

We ablate over four key components of \ours{}: (1) the number of critics, (2) cross-critic action selection, (3) the edit parameterization, and (4) the number of edit policy and critic ensemble sets.

\begin{figure}[h!]
    \centering
    \vspace{-0.1cm}
    \includegraphics[width=0.99\columnwidth]{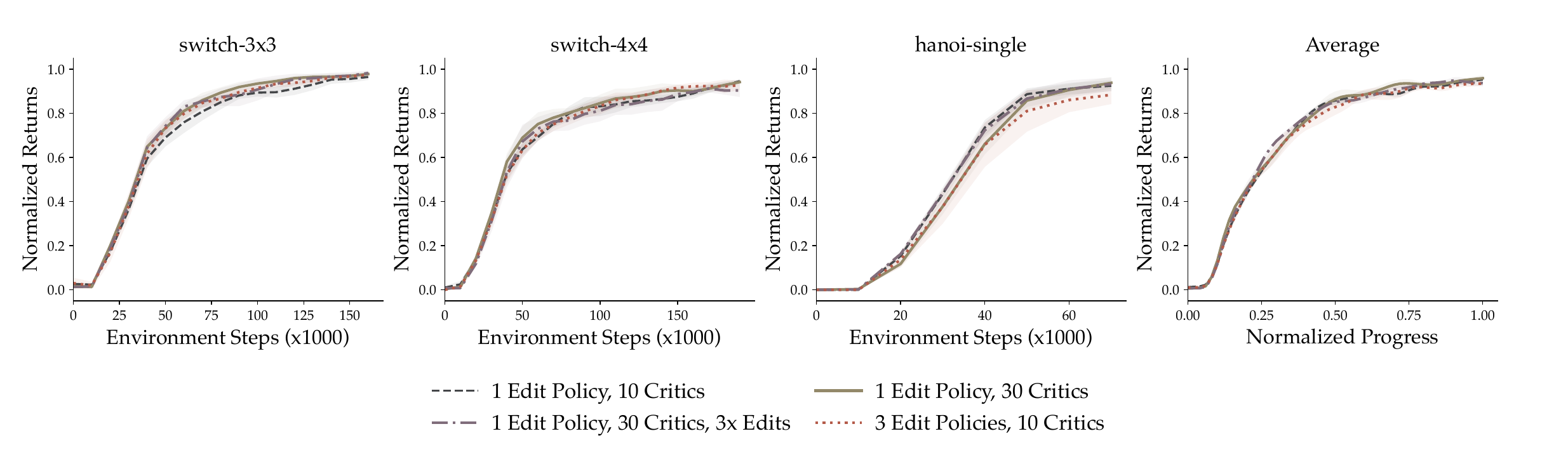}
    \vspace{-0.3cm}
    \caption{
        \footnotesize
        \textbf{Critic ensemble size and number of edits.} With a single edit policy, increasing
        the ensemble from 10 to 30 critics and increasing the number of edits do not improve performance.
    }
    \vspace{-0.3cm}
    \label{fig:critics}
\end{figure}

\paragraph{Does a larger critic ensemble or more edits help?}
A natural question is whether the errors from critic learning can be reduced from simply having more critics. To evaluate this, we first perform an experiment with a single edit policy like in EXPO, and increase the critic ensemble size from 10 to 30 critics, matching the total number
of critics in \ours{} with $K = 3$. As shown in \Cref{fig:critics}, this does not improve performance over a single edit policy and a single critic ensemble with 10 critics. This shows that simply increasing the number of critics does not make the improvement step stronger and help performance, because a single edit policy is trained
against every critic in the ensemble, so their errors remain correlated and
can be exploited together. To test out whether the performance gain could be from simply having more diverse edits, we also show a setting that samples three edits per base action with a single edit policy to match the number of candidates in \ours{}, and a setting that uses the original critic ensemble size of 10 and performs 3$\times$ edits. The results show adding more edit policies does not resolve this issue when they share the same critic ensemble.  

\paragraph{How important is cross-critic selection?}
Since adding critics to an ensemble with a single edit policy does not help, this shows the benefit of \ours{}
comes from the independent critic and edit sets. To evaluate the importance of cross-critic action selection, we keep $K = 3$ pairs but
change how the nominees are scored in stage two of \Eqref{eq:selection}:
(i) \emph{own score}, in which each nominee is scored only by the critic of
the edit policy that proposed it, and (ii) \emph{single critic ensemble}, in which
all nominees are scored by the same ensemble of critics. Both variants perform
substantially worse than \ours{}. \emph{Own score} performs worst,
close to EXPO early in training. When each action is judged by the critic
that proposed it, the errors in the critic approximation tend to affect action selection. With a single
critic ensemble, the nominee proposed by that ensemble's own edit policy is
favored for the same reason. Independent sets of edit and critics therefore improve performance only when combined with cross-critic selection,
which ensures that every nominee is judged by critics it was not trained to
exploit.

\begin{figure}[h!]
    \centering
    \vspace{-0.1cm}
    \includegraphics[width=0.99\columnwidth]{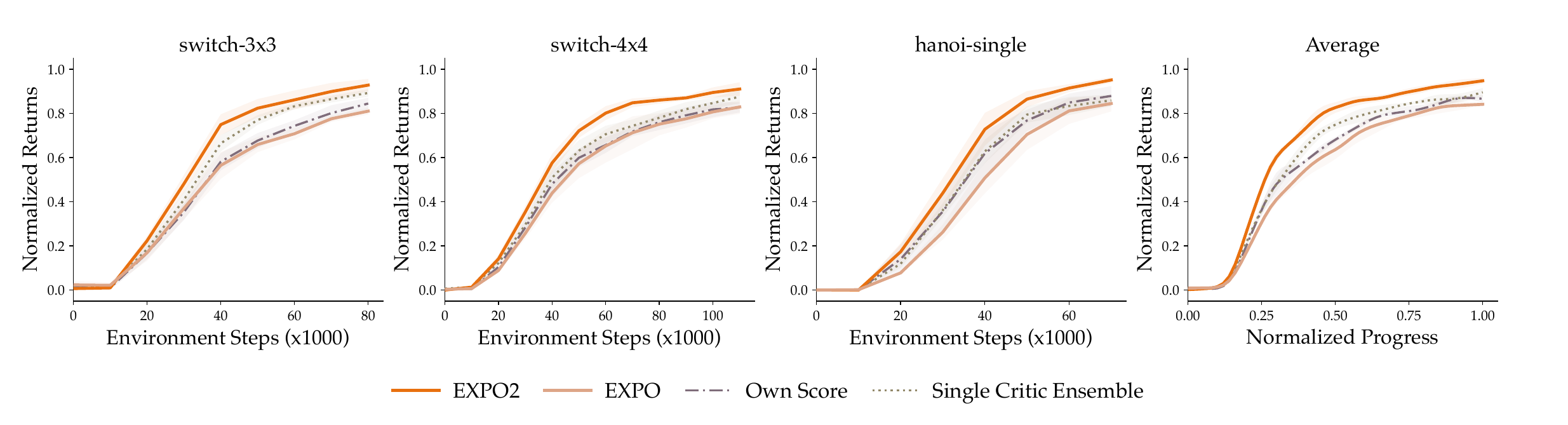}
    \vspace{-0.3cm}
    \caption{
        \footnotesize
        \textbf{Cross-critic selection.} Scoring nominees by their own
        critic or by a single critic ensemble removes most of the benefit of
        independent pairs; \ours{} outperforms all variants.
    }
    \vspace{-0.3cm}
    \label{fig:selection}
\end{figure}

\begin{figure}[h!]
    \centering
    \vspace{-0.1cm}
    \includegraphics[width=0.99\columnwidth]{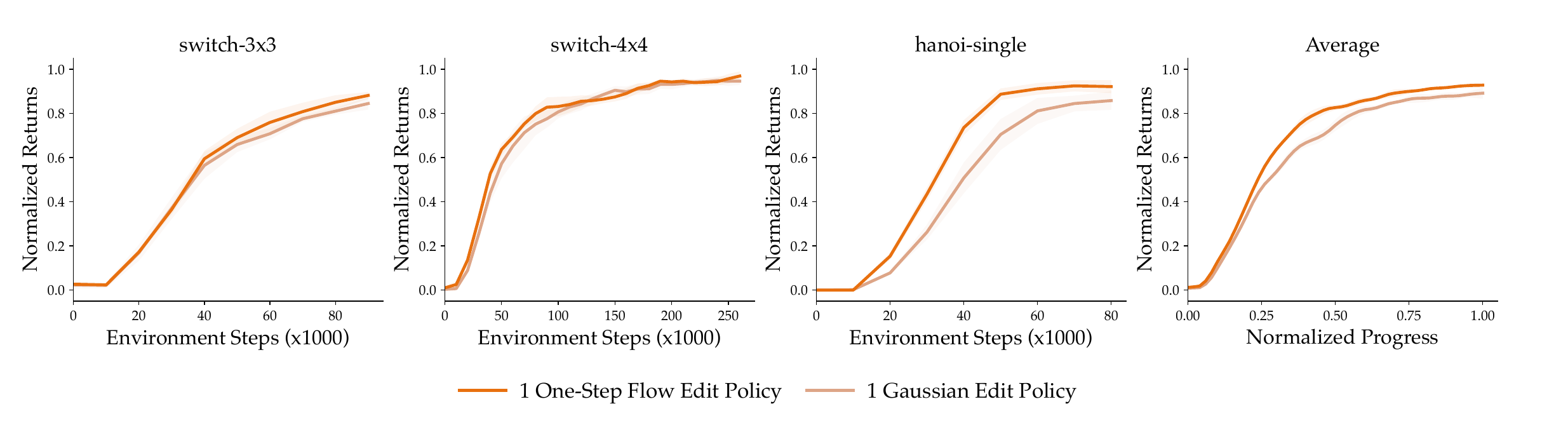}
    \vspace{-0.3cm}
    \caption{
        \footnotesize
        \textbf{Edit parameterization.} With a single edit policy, a one-step
        flow edit outperforms a Gaussian edit on average, most notably on
        \texttt{hanoi-single}.
    }
    \vspace{-0.3cm}
    \label{fig:edit}
\end{figure}

\paragraph{How much does the flow edit help?}
\ours{} relaxes the parameterization of the edit policy to no longer only include a Gaussian policy. In practice, for our experiments \ours{} uses a one-step flow policy, which can better represent multimodal edits compared to a Gaussian edit policy. We perform experiments in Figure~\ref{fig:edit} to examine how much this affects performance.
With a single edit policy, the flow edit
improves average performance over the Gaussian edit, with the largest gain on
\texttt{hanoi-single}, and performs comparably on the \texttt{switch} tasks. The more expressive flow edit accounts for part of the performance gain, but not all of it, and with the same flow edit, three
sets of edit and critics outperform a single set, as we show next.

\begin{figure}[h!]
    \centering
    \vspace{-0.1cm}
    \includegraphics[width=0.99\columnwidth]{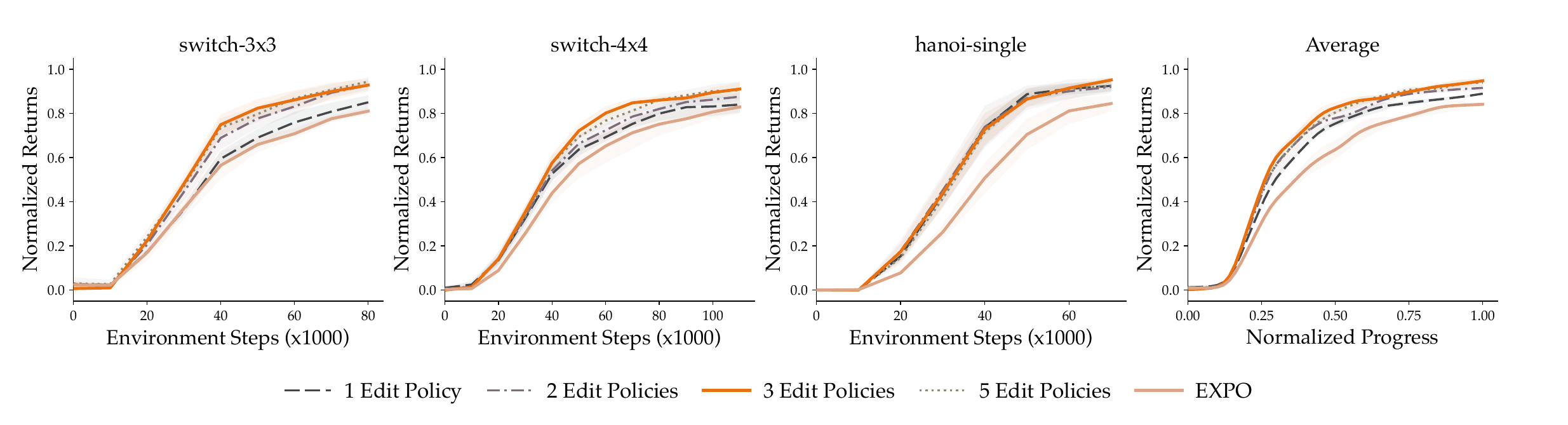}
    \vspace{-0.3cm}
    \caption{
        \footnotesize
        \textbf{Number of edit critic ensemble sets.} Performance improves from one
        to three pairs and saturates beyond three.
    }
    \vspace{-0.3cm}
    \label{fig:k}
\end{figure}

\paragraph{How does the number of edit and critic sets affect performance?}
We vary the number of sets of edit and critic ensembles $K \in \{1, 2, 3, 5\}$
(Figure~\ref{fig:k}). Performance improves consistently from one to three
pairs, most clearly on \texttt{switch-3x3} and \texttt{switch-4x4}, and
saturates beyond three, with five pairs performing similarly to three. All
variants outperform EXPO. This suggests that a small number of independent
sets captures most of the benefit, so we use $K = 3$ in all experiments as a
balance between performance and training cost.

\subsection{What Does \ours{} Improve over EXPO? (Q3)} \label{sec:vs-expo}

Beyond improvements in overall sample efficiency and performance in Section~\ref{sec:results}, we examine two additional axes where \ours{} improves upon EXPO. 

\begin{figure}[t!]
    \centering
    \vspace{-0.2cm}
    \includegraphics[width=0.99\columnwidth]{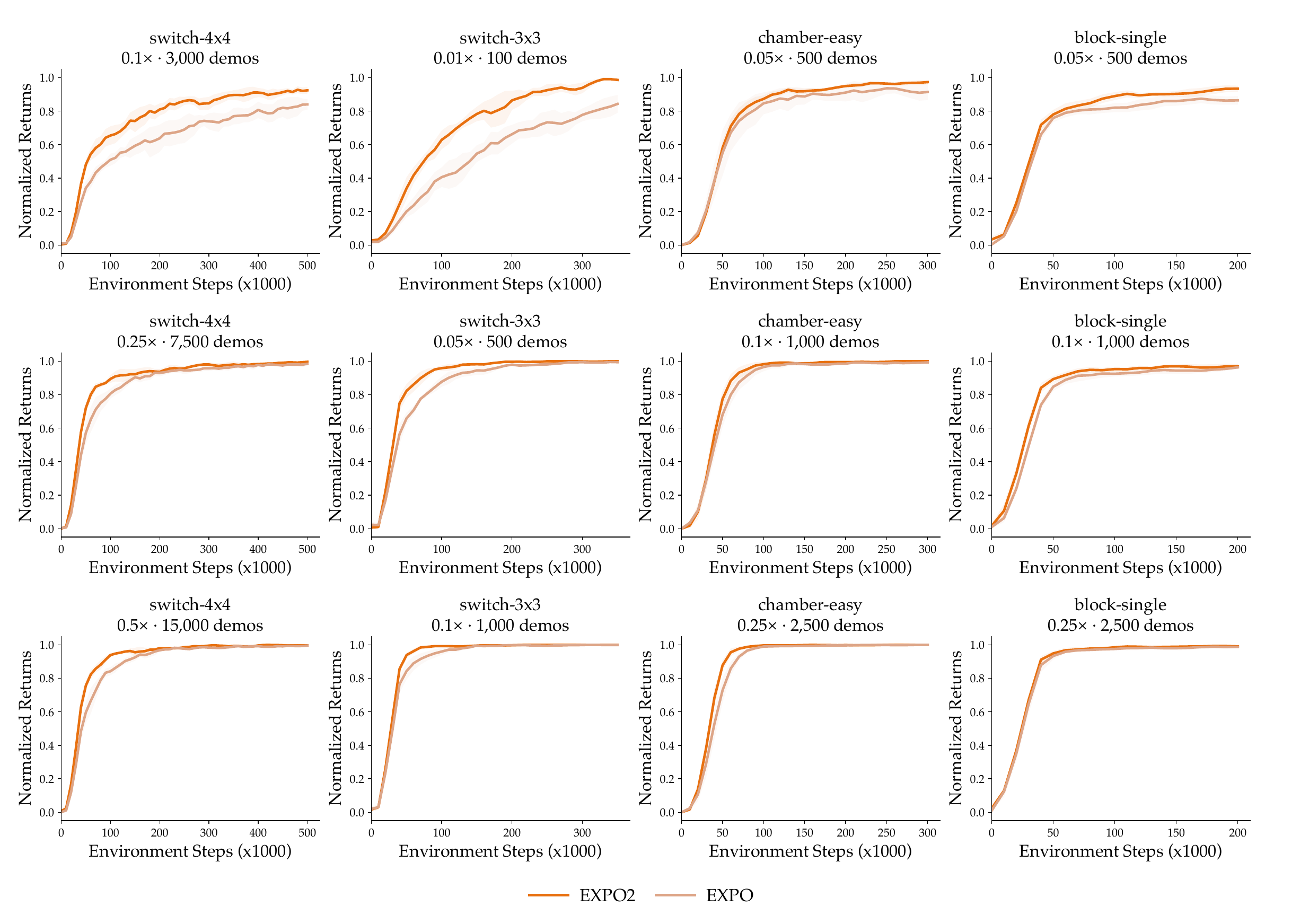}
    \vspace{-0.3cm}
    \caption{
        \footnotesize
        \textbf{Effect of prior data size.} Each row corresponds to a different fraction of the offline dataset, increasing from top to bottom. The advantage of \ours{}
        over EXPO is larger as there is less data.
    }
    \vspace{-0.3cm}
    \label{fig:data}
\end{figure}

\paragraph{\ours{} learns more effectively from limited data.}
We vary the size of the offline dataset on \texttt{switch-4x4},
\texttt{switch-3x3}, \texttt{chamber-easy}, and \texttt{block-single}
(Figure~\ref{fig:data}). The trend shows that the performance difference between \ours{} and EXPO is larger with smaller datasets. Even for simple tasks where \ours{} and EXPO saturate at the same performance, with the smallest datasets, \ours{} clearly outperforms EXPO. On \texttt{switch-3x3} with only 100 demonstrations, \ours{}
reaches nearly 100\% success, while EXPO learns to roughly 85\%; on
\texttt{switch-4x4} with 3{,}000 demonstrations, \ours{} reaches 80\% success
in less than half the environment steps EXPO requires. As the dataset grows,
both methods approach 100\% success, and \ours{} retains a small advantage in
sample efficiency. This is consistent with our motivation. With less data, the
critic is less accurate away from the demonstrations, so selecting actions
with a single critic is more likely to execute and imitate
actions that correspond to errors in the critic. 

\begin{figure}[t!]
    \centering
    \vspace{-0.2cm}
    \includegraphics[width=0.99\columnwidth]{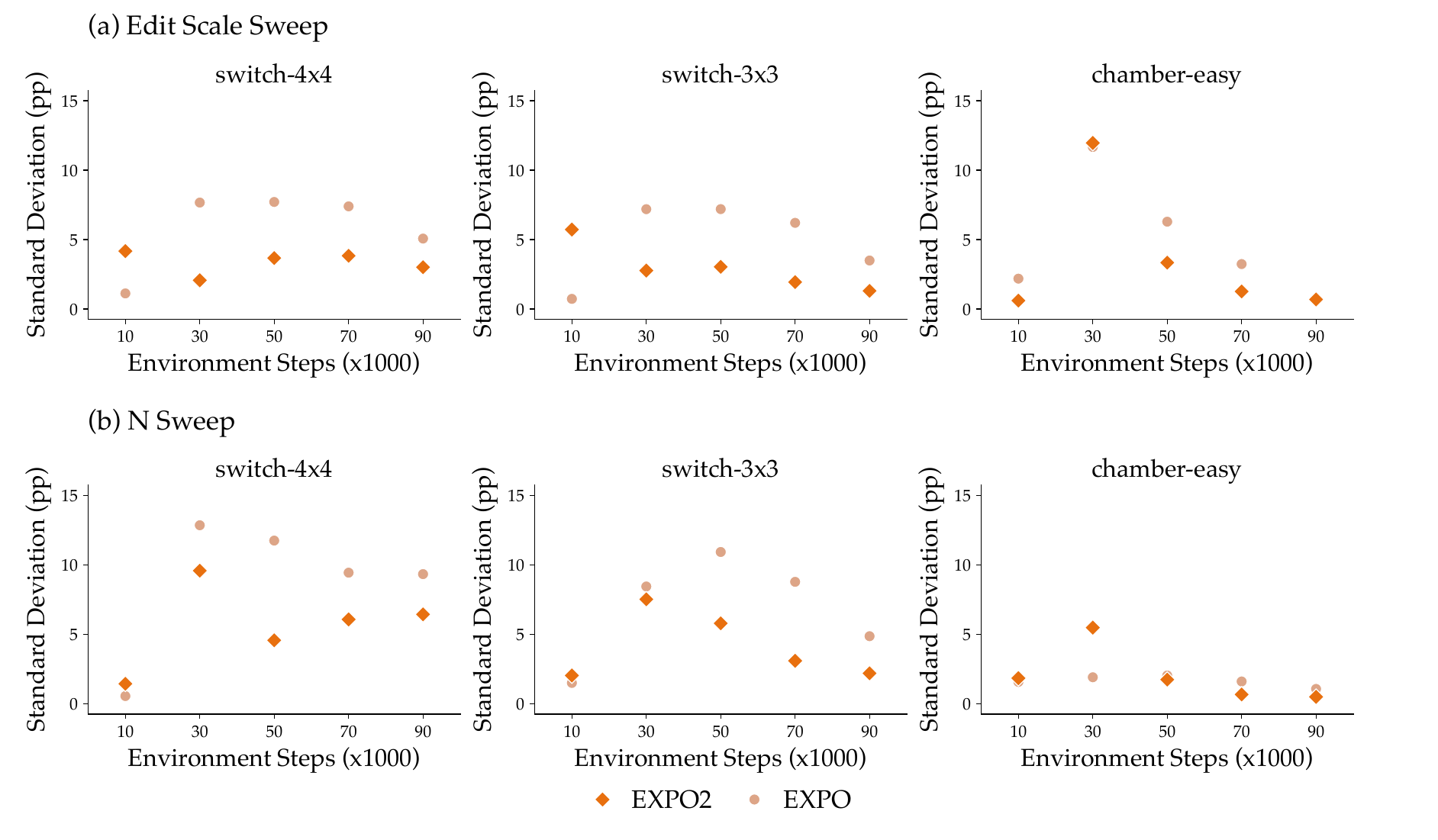}
    \vspace{-0.3cm}
    \caption{
        \footnotesize
        \textbf{Hyperparameter sensitivity.} Standard deviation of the
        normalized return across (a) edit scales and (b) numbers of sampled
        actions $N$, measured at five points in training. Lower is less
        sensitive. \ours{} is substantially less sensitive than EXPO to both
        hyperparameters on the \texttt{switch} tasks, and comparable on
        \texttt{chamber-easy}.
    }
    \vspace{-0.3cm}
    \label{fig:sensitivity}
\end{figure}

\paragraph{\ours{} is less sensitive to hyperparameters.}
The edit scale $\beta$ and the number of sampled
actions $N$ are important hyperparameters for EXPO and \ours{}. We vary $\beta \in \{0.05, 0.1, 0.3, 0.6\}$ and
$N \in \{4, 8, 16, 32\}$ on \texttt{switch-4x4}, \texttt{switch-3x3}, and
\texttt{chamber-easy}, and measure the standard deviation of the normalized return
across settings at five points in training (Figure~\ref{fig:sensitivity}).
Except for the first evaluation at 10K steps, when both methods are still near zero success,
\ours{} varies substantially less than EXPO across the performance of different hyperparameters. On the \texttt{switch} tasks, the
standard deviation across edit scales is typically 2--4 percentage points for
\ours{} and 6--8 for EXPO, and across values of $N$ it is roughly 2--10 for
\ours{} and 8--13 for EXPO. On \texttt{chamber-easy}, both methods are
relatively insensitive. Together with the results in
Section~\ref{sec:results}, \ours{} achieves high performance out of the box without tuning.
\section{Discussion} \label{sec:discussion}

In this work, we propose \ours{}, a method for training expressive policies with reinforcement learning given an offline dataset. By attaching multiple
sets of edit policy and critic ensembles, each trained independently, and evaluating
proposed actions under all critic ensembles, \ours{} strengthens the improvement step for better sample efficiency and performance while retaining the stability that makes EXPO effective. Despite the
promising results, \ours{} has limitations. First, training $K$ sets of edit and critics and sampling many actions for each TD backup is computationally
expensive. We leave improving computational efficiency for future work.
Furthermore, like EXPO, \ours{} assumes some prior to start training, such as
a pretrained policy, offline data, or human feedback. While we find that it
remains effective with few demonstrations, learning without any prior remains
an interesting problem.

\section{Acknowledgments}

This work was supported in part by NSF CAREER, NSF \#1941722, RAI Institute, ONR grant N00014-22-1-2293, and ONR grant N00014-22-1-2621. We thank Google Cloud for
providing TPU resources and credits.

\nocite{dong2025reinforcementlearningimplicitimitation,dong2026faster,dong2026qlearningworldmodels}

\bibliography{iclr2026_conference}
\bibliographystyle{iclr2026_conference}

\appendix

\section{Environment and Dataset Details} \label{app:datasets}

\paragraph{OCBench.}
We use \texttt{switch-3x3}, \texttt{switch-4x4}, \texttt{hanoi-single},
\texttt{chamber-easy}, \texttt{block-single}, and \texttt{block-double}
from OCBench~\citep{park2026behavioralcloningmystery}.
\texttt{switch} requires pressing buttons until they are all the same color.
\texttt{hanoi} requires moving disks between pegs under the rules of the Tower of Hanoi.
\texttt{chamber} requires manipulating multiple objects, such as moving blocks,
opening drawers, and pressing buttons to lock windows.
\texttt{block} requires picking up blocks and placing them at target locations,
stacking them, or arranging them in a grid.
All six tasks use a sparse binary reward indicating task completion.
We use the \texttt{lite} version of \texttt{task1} for all six tasks and report normalized return.

\paragraph{Robomimic.}
We use \texttt{Lift}, \texttt{Can}, \texttt{Square}, and \texttt{Tool Hang}
from Robomimic~\citep{pmlr-v164-mandlekar22a}, in which a robot arm must lift
a cube, move a can into a bin, insert a square nut onto a peg, and hang a
tool on a hook, respectively. \texttt{Tool Hang} requires the most precision
and the longest horizon.
All four tasks use a sparse binary reward indicating task completion.
We use the proficient-human (PH) demonstration datasets.

\paragraph{Dataset sizes.}
Table~\ref{tab:datasets} lists the number of demonstrations and the episode
horizon for each task in the main experiments (Section~\ref{sec:results}).
For the dataset-size experiments (Section~\ref{sec:vs-expo}), we use only the first demonstrations of each dataset, with the number of demonstrations given in Figure~\ref{fig:data}.

\begin{table}[h]
    \centering
    \caption{\textbf{Tasks and datasets} used in the main experiments.}
    \label{tab:datasets}
    \begin{tabular}{llcccc}
        \toprule
        Domain & Task & Demonstrations & Horizon & Chunk size & Online steps \\
        \midrule
        \multirow{6}{*}{OCBench}
            & \texttt{switch-3x3}   & 10,000 & 300 & 5 & 60K  \\
            & \texttt{switch-4x4}   & 15,000 & 300 & 5 & 125K \\
            & \texttt{hanoi-single} & 10,000 & 300 & 5 & 80K  \\
            & \texttt{chamber-easy} &  1,000 & 500 & 5 & 80K  \\
            & \texttt{block-single} & 10,000 & 200 & 5 & 120K \\
            & \texttt{block-double} & 30,000 & 400 & 5 & 500K \\
        \midrule
        \multirow{4}{*}{Robomimic}
            & \texttt{Lift}      &   5 & 400 & 1 & 300K \\
            & \texttt{Can}       &  50 & 400 & 1 & 300K \\
            & \texttt{Square}    & 100 & 400 & 1 & 300K \\
            & \texttt{Tool Hang} & 200 & 700 & 1 & 250K \\
        \bottomrule
    \end{tabular}
\end{table}

\section{Implementation Details and Hyperparameters} \label{app:hyperparameters}

\paragraph{Setting.}
All experiments use online RL with offline data.
All networks are initialized from scratch, without pretraining on the offline dataset.
Following RLPD~\citep{pmlr-v202-ball23a}, half of each mini-batch is sampled from the offline dataset and the other half from the online replay buffer.

\paragraph{Action chunking.}
On OCBench, all methods in the main experiments in Figure~\ref{fig:main} use action chunks of length 5 and train the critic with five-step TD backups.
Each chunk is executed open loop. In EXPO and \ours{}, each edit policy edits
the full chunk proposed by the base policy. On Robomimic, we use a
chunk size of 1, so each policy outputs a single action and the critic is
learned with standard one-step TD backups.

\paragraph{\ours{}.}
The base policy is a DDPM diffusion policy, as in EXPO~\citep{dong2026expo}, and is trained with the imitation loss on the mixed offline and online mini-batches
described above.
\ours{} uses $K = 3$ edit and critic ensemble sets.
Each edit policy is a one-step flow edit, and each critic
is a REDQ ensemble~\citep{chen2021randomized}. 
Table~\ref{tab:hparams} lists all hyperparameters. We use different chunk sizes across benchmarks to show that \ours{} performs
well with different chunk sizes, and we set $N$ based on the chunk size without
tuning. For baselines that also sample multiple actions, we use the same $N$.
The edit scale is the most important hyperparameter of both \ours{} and EXPO.
We use edit scales of 0.05 for every task without tuning, inherited from the best setting in the EXPO paper. Practitioners with a tuning budget may find $\beta$ the most impactful hyperparameter to adjust, though EXPO2 is substantially less sensitive to it than EXPO (~\Cref{sec:vs-expo}).

\begin{table}[h]
    \centering
    \caption{\textbf{Hyperparameters of \ours{}}.
    Values that differ from EXPO are marked with $^\dagger$.}
    \label{tab:hparams}
    \begin{tabular}{ll}
        \toprule
        Hyperparameter & Value \\
        \midrule
        Optimizer & Adam\\
        Learning rate & 3e-4\\
        Batch size & 256 \\
        Discount $\gamma$ & 0.99 \\
        Update-to-data ratio & 20 \\
        Target network update rate $\tau$ & 0.005 \\
        Offline/online sampling ratio & 0.5 \\
        Action chunk size & 5 (OCBench), 1 (Robomimic) \\
        \midrule
        \multicolumn{2}{l}{\textit{Base policy}} \\
        Architecture & $3 \times 256$\footnotemark \\
        Diffusion steps $T$ & 10 \\
        EMA rate for evaluation & 0.001 \\
        \midrule
        \multicolumn{2}{l}{\textit{Edit policy and critics}} \\
        Number of pairs $K^\dagger$ & 3 \\
        Edit scales $\beta$ & (0.05, 0.05, 0.05) \\
        Edit parameterization$^\dagger$ & One-step flow \\
        Edit policy architecture & MLP, $3 \times 256$ \\
        Sampled base actions $N$ & 32 (OCBench), 8 (Robomimic) \\
        Critic ensemble size $M$ & 10 \\
        Critic subset size $m$ & 2 \\
        Critic architecture & MLP, $3 \times 256$, layer norm \\
        \bottomrule
    \end{tabular}
\end{table}

\paragraph{Evaluation and compute.}
We evaluate every 10K environment steps on OCBench and every 25K
environment steps on Robomimic over 100 episodes. We
report the mean over 3 seeds, with shaded regions showing
one standard deviation across seeds.
Experiments were run on a single TPU v5e chip; a single
run of \ours{} takes approximately 20 hours, compared with 8
hours for EXPO.

\section{Baselines}
\label{app:baselines}

\paragraph{EXPO~\citep{dong2026expo}.}
EXPO is an online RL algorithm that combines a base policy trained with a supervised objective and an edit policy that refines its sampled actions. It selects the action with the highest Q-value among the original and edited candidates. We use the same hyperparameters as listed in Table~\ref{tab:hparams}, except for the hyperparameters specific to \ours{}.

\paragraph{RLPD~\citep{pmlr-v202-ball23a}.}
RLPD is an off-policy RL algorithm that leverages offline data by sampling half of each mini-batch from offline data and half from online data. Together with layer normalization and a critic ensemble, RLPD achieves strong sample efficiency with a Gaussian policy, outperforming several offline-to-online methods without any offline pretraining.

\paragraph{FQL~\citep{pmlr-v267-park25f}.}
FQL is a flow-based RL algorithm that trains a one-step policy to maximize Q-values while distilling from a BC flow policy. By optimizing the one-step policy, it avoids costly and unstable backpropagation through the iterative flow steps. We train FQL from scratch using mixed offline and online mini-batches.

\paragraph{IDQL~\citep{hansenestruch2023idqlimplicitqlearningactorcritic}.}
IDQL trains a diffusion policy with an imitation loss and a critic using implicit Q-learning~\citep{kostrikov2022offline}. It samples multiple action candidates from the diffusion policy and selects the one with the highest Q-value.

\paragraph{QAM~\citep{li2026qlearning}.}
QAM trains a flow policy to maximize Q-values while remaining close to a behavior flow policy trained with an imitation loss. Its adjoint matching loss uses the critic’s action gradient to supervise each intermediate flow step, without backpropagating through the entire denoising process.

\paragraph{OGPO~\citep{patil2026ogpo}.}
OGPO is an off-policy RL algorithm that trains a flow policy with a PPO-style objective. It uses an off-policy critic to evaluate sampled actions and estimate advantages without additional environment interaction, retaining the sample efficiency of off-policy learning.

\paragraph{GSBR~\citep{xu2026gsbrgeometricsupportbehavior}.}
GSBR is an online RL algorithm that trains a policy that finds actions with high Q-values near candidates sampled from a pretrained base policy. It penalizes actions that move too far from these candidates to prevent the policy from exploiting critic errors.

\paragraph{Implementation details.}
For EXPO, we use the official implementation.
For RLPD, IDQL, FQL, QAM, OGPO, and GSBR, we adapt the official
implementations to our experimental setting.
We tune the expectile for IDQL, the BC coefficient for FQL,
the inverse temperature coefficient for QAM, the PPO clip $\epsilon$
for OGPO, and the quantile for the support radius in GSBR.
All baselines use the same action chunk sizes as \ours{} and are trained
without offline pretraining, using an update-to-data ratio of 20 and
an offline sampling ratio of 0.5.

\footnotetext{
On \texttt{block-double}, we use the larger network from OCBench’s FBC policy, as the default base policy achieves near-zero success in behavioral cloning on this task. We also use the same network for the base policies in the baselines.
}

\end{document}